\ifdefined\XeTeXversion\else\pdfoutput=1\fi

\documentclass[11pt]{article}

\usepackage[preprint]{acl}

\usepackage{times}
\usepackage{latexsym}
\usepackage[T1]{fontenc}
\usepackage[utf8]{inputenc}
\usepackage{microtype}
\usepackage{inconsolata}
\usepackage{booktabs}
\usepackage{graphicx}
\usepackage{hyperref}
\usepackage{url}
\usepackage{amsmath}
\usepackage{amssymb}
\usepackage{multirow}
\usepackage{xcolor}
\usepackage{cleveref}
\usepackage{tikz}

\newcommand{\dataset}[1]{\textsc{#1}}
\newcommand{\Tone}{\textsc{Emotion}}
\newcommand{\Ttwo}{\textsc{Shift}}
\newcommand{\Tthree}{\textsc{Look}}

\title{ArtEmotion-28: A 28-Language Benchmark for\\
Culture-Dependent Emotion in Vision and Language}

\author{
  \textbf{Ibrahim Said Ahmad\textsuperscript{1*}},
  \textbf{Youssef Mohamed\textsuperscript{2*}},
  \textbf{Idris Abdulmumin\textsuperscript{3}},
  \textbf{Shamsuddeen Hassan Muhammad\textsuperscript{4}}
  \\
  \textsuperscript{1}University of Wisconsin--Stevens Point,
  \textsuperscript{2}King Abdullah University of Science and Technology (KAUST),
  \\
  \textsuperscript{3}University of Pretoria,
  \textsuperscript{4}Imperial College London
  \\
  \textsuperscript{*}Contact: \texttt{ibrahimsaidahmad@outlook.com}, \texttt{youssef.mohamed@kaust.edu.sa}
}

\begin{document}
\maketitle

\begin{abstract}
Vision-language systems for emotion are typically built and evaluated on the
assumption that an image evokes the same feelings in every culture. However,
the same painting can be received positively by all of its English annotators
and by none of its Swahili ones, so models
trained predominantly on Western annotations risk misreading emotion for much
of the world's population. In this work, we introduce \dataset{ArtEmotion-28},
a benchmark that tests this assumption with emotional responses to the
same paintings from native speakers of 28 languages, most of them African and
Asian. We use \dataset{ArtEmotion-28} to evaluate models across several
settings through three tasks: (i)~classifying the emotion expressed in a
caption, with and without the painting; (ii)~predicting how a painting's
emotional reception shifts from one language to another; and (iii)~predicting
each language's reception from the image alone. Our experimental results, spanning baselines from frozen encoders to fine-tuned and zero-shot vision-language models, show that the image is difficult to exploit. Fusion improves weak text-only models but not fine-tuned ones, and image features shared across languages capture almost none of the cross-language contrast that language-specific features recover. Zero-shot
vision-language models benefit most from the painting, yet remain far below a
character $n$-gram classifier; moreover, when prompted to respond as a typical
speaker of a given language, they reproduce almost none of the differences
between languages.

\end{abstract}

\begin{figure*}[t]
\centering
\resizebox{\textwidth}{!}{\input{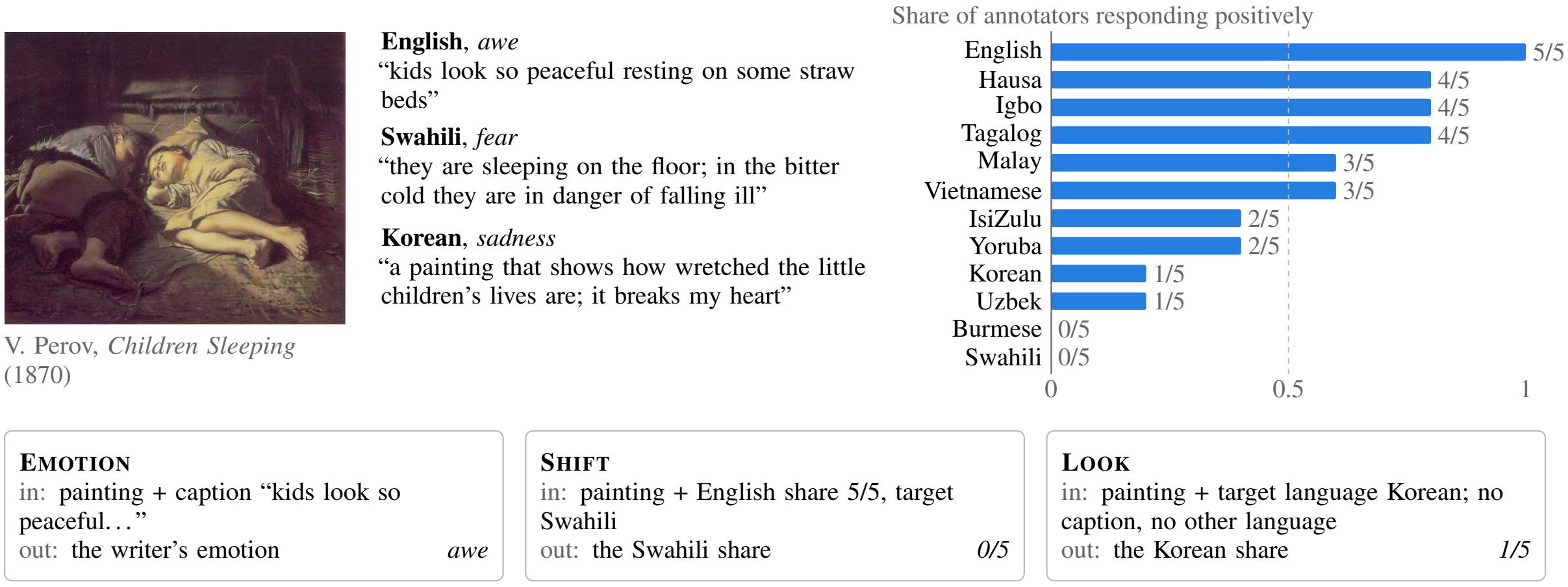}}
\caption{\textbf{The same painting, received differently.} Top left: captions by
annotators of three languages, with the emotion each chose (Swahili and Korean
translated by us). Top right: the share of each
language's annotators who chose a positive emotion, for the 12 languages with
at least five annotators of this painting. Bottom: what each task gives a
system and asks it to predict for this painting.}
\label{fig:example}
\end{figure*}

\section{Introduction}

Emotion-aware vision-language systems are trained predominantly on English
image--text pairs and evaluated against a single label per item. Both choices
assume that what an image evokes is largely independent of who views it.
However, research in cultural psychology has shown that emotion recognition is
more accurate within cultural groups than across
them~\citep{elfenbein2002universality}, and that the emotion categories people
use are shaped by their language~\citep{doi:10.1111/j.1745-6916.2006.00003.x,barrett2007language}.
Quantifying this variation for images across culture is difficult, because most multilingual
multimodal datasets pair each language with a different set of images,
confounding cultural variation with
differences in content.

Art provides a way to remove this confound. In
ArtELingo-28~\citep{mohamed-etal-2024-culture}, native speakers of 28
languages described their emotional responses to the same WikiArt
paintings. Because the image is held fixed and only the viewer's language
varies, differences in response reflect interpretation rather than content
(\Cref{fig:example}). We build on this resource to introduce
\dataset{ArtEmotion-28}, a benchmark with three tasks:
\Tone{}, which classifies the emotion expressed in a caption with and without
the painting; \Ttwo{}, which predicts how a painting's sentiment shifts from
one language to another; and \Tthree{}, which predicts each language's
sentiment from the painting alone. Evaluating systems on this data, however, raises two challenges that can result in misleading conclusions:

\begin{enumerate}
  \item \textbf{The image can be ignored.} In \Tone{}, the label is chosen by
  the author of the caption, so a nominally multimodal model can perform well
  from the text alone, much as hypothesis-only models do on
  NLI~\citep{gururangan-etal-2018-annotation,poliak-etal-2018-hypothesis} and
  question-only models do on VQA~\citep{goyal2017making}. A higher score with
  the image therefore does not show that the image was used.
  \item \textbf{Targets are noisy.} Each (painting, language) pair typically
  has only five responses, so its observed sentiment share is a coarse
  estimate of the language's true rate. Under this noise, common metrics such
  as Jensen--Shannon divergence against the observed share, or the correlation
  between predicted and observed shifts, reward the wrong predictions
  (\cref{sec:scoring}).
\end{enumerate}

We address both challenges directly. To test whether a system uses the image,
we pair every evaluation caption with a decoy painting and apply a McNemar
test to the two predictions; to handle noisy targets, we score with proper
scoring rules and report explicit noise limits. Applying this framework to
baselines ranging from frozen encoders to fine-tuned and zero-shot
vision-language models, we find that the image is easy to condition on but
hard to gain from: every multimodal system passes the image check, yet the
painting improves emotion classification only for weak text encoders, and
zero-shot vision-language models remain well below a character $n$-gram
classifier. Moreover, when prompted to respond as a typical speaker of a given
language, these models reproduce almost none of the observed cross-language
differences.

\paragraph{Contributions.}
Our main contributions are as follows:
\begin{enumerate}
  \item \dataset{ArtEmotion-28}, a benchmark for culture-dependent emotion in
  vision and language, covering responses to the same paintings from native
  speakers of 28 languages through three complementary tasks
  (\cref{sec:data,sec:tasks}).
  \item A decoy-based evaluation of image use, in which every evaluation caption is
  paired with a decoy painting and a McNemar test determines whether a
  multimodal system conditions on the image. This is complemented by a
  consistency check for text-only systems and validated on synthetic runs.
  \item A scoring framework for five-annotator labels, comprising log loss for
  distributions, within-painting contrast for cross-language differences, and
  noise limits for both.
  \item Baselines ranging from frozen encoders to fine-tuned and zero-shot
  vision-language models, with an analysis of when the image helps and which
  visual properties carry language-specific meaning.
\end{enumerate}

\section{Related Work}

\paragraph{Emotion and art.}
ArtEmis \cite{Achlioptas_2021_CVPR} collected English emotion labels and
explanations for WikiArt paintings, ArtEmis~2.0 \cite{mohamed2022okay}
balanced their valence, and ArtELingo \cite{mohamed2022artelingo} and
ArtELingo-28 \cite{mohamed-etal-2024-culture} added Arabic and Chinese, and
then 25 more languages. These resources were built for captioning and
affective explanation. We reuse ArtELingo-28's annotations, but define tasks,
splits and scoring that isolate cross-language differences.

\paragraph{Culture in vision-language models.}
Image datasets over-represent North American and European content
\cite{shankar2017no,NEURIPS2023_d08b6801}, and models answer questions about
non-Western images less accurately \cite{nayak-etal-2024-benchmarking,
romero2024cvqa}. Language models reflect the opinions of some populations more
than others \cite{santurkar2023whose,durmus2024towards}, including Anglocentric
norms of emotion \cite{havaldar-etal-2023-multilingual}. These works mostly ask
whether a model knows what is \emph{depicted}. We ask whether it knows how the
same depiction is \emph{received}.

\paragraph{Does a multimodal model use each modality?}
Unimodal shortcuts are a known failure of multimodal benchmarks: VQA models
answer from question priors \cite{goyal2017making,agrawal2018dont}, and
vision-and-language transformers draw less on vision than on language
\cite{frank-etal-2021-vision}. Measures such as the perceptual score
\cite{gat2021perceptual} and MM-SHAP \cite{parcalabescu-frank-2023-mm}
quantify modality reliance for a model the evaluator can run. Our decoy test
needs only a submitted prediction file. It turns the question into a
significance test that a system ignoring the image passes at the nominal
error rate.

\paragraph{Label variation.}
Disagreement between annotators is increasingly treated as signal rather than
noise \cite{plank-2022-problem,uma2021learning,davani-etal-2022-dealing}. We
take this view between languages: the targets of \Ttwo{} and \Tthree{} are
distributions, not majority labels. We also account for the sampling noise
that small numbers of annotators add to them.

\section{Data}
\label{sec:data}

\subsection{Source}

ArtELingo-28 \cite{mohamed-etal-2024-culture} contains, for WikiArt paintings,
free-text captions and an emotion label from native speakers of 28 languages
(\cref{tab:languages}). Each annotator chose one of eight emotions,
\emph{amusement}, \emph{awe}, \emph{contentment}, \emph{excitement},
\emph{anger}, \emph{disgust}, \emph{fear} and \emph{sadness}, or
\emph{something else}, and explained the choice in their own language.
Annotator recruitment and the collection protocol are described by
\citet{mohamed-etal-2024-culture}. 
In \dataset{ArtEmotion-28}, we drop \emph{something else} and the few responses labelled
\emph{other} (7.6\% in all), and map the first four emotions (amusement, awe, contentment, excitement) to positive valence and the last four (anger, disgust, fear, sadness) to
negative \cite{russell_circumplex_1980}.

\begin{table}[t]
\centering
\small
\begin{tabular}{@{}lp{0.62\columnwidth}@{}}
\toprule
\textbf{Region} & \textbf{Languages} \\
\midrule
West Africa & Hausa, Igbo, Yoruba \\
East Africa & Swahili, Kinyarwanda, Emakhuwa \\
Southern Africa & IsiZulu, IsiXhosa, Setswana, IsiNdebele \\
North Africa & Darija \\
West Asia & Arabic, Turkish \\
South Asia & Hindi, Tamil, Urdu \\
Central Asia & Kazakh, Kyrgyz, Uzbek \\
Southeast Asia & Burmese, Indonesian, Malay, Tagalog, Thai, Vietnamese \\
East Asia & Chinese, Korean \\
Other & English \\
\bottomrule
\end{tabular}
\caption{Languages of ArtEmotion-28, grouped by region.}
\label{tab:languages}
\end{table}

\subsection{Splits}

We use 1,658 of ArtELingo-28's paintings (173,745 annotations) and split them
at the painting level, so that each painting, with all its annotations in every
language, is in exactly one split: 1,572 paintings for training and 86 for development. %

\subsection{Statistics}

\Cref{tab:data} gives the size of each task. The emotions are imbalanced, from
contentment (32.6\% of training instances) to anger (2.3\%), and the positive
share varies by language from 47.2\% (Kyrgyz) to 83.8\% (Arabic). Three
languages (IsiNdebele, IsiXhosa and Kazakh) have no (painting, language) pair
with five annotators and appear only in \Tone{}.

\begin{table}[t]
\centering
\small
\resizebox{\columnwidth}{!}{%
\begin{tabular}{@{}lrr@{}}
\toprule
 & \textbf{Train} & \textbf{Dev} \\
\midrule
Paintings & 1,572 & 86 \\
\Tone{} instances & 152,447 & 8,057 \\
\quad languages & 28 & 28 \\
\Ttwo{} triples & 161,668 & 2,320 \\
\quad target languages & 25 & 21 \\
\Tthree{} (painting, language) pairs & 16,019 & 849 \\
\quad languages & 25 & 22 \\
\bottomrule
\end{tabular}}
\caption{Size of each task. \Tone{} counts exclude decoys, which double the
evaluation files.}
\label{tab:data}
\end{table}

\section{Tasks}
\label{sec:tasks}

Each task asks a different question about the same data. A \emph{share} is the
fraction of a language's annotators of a painting who responded positively.
Only (painting, language) pairs with at least five annotators define a share.

\paragraph{\Tone{}: does the image add to the words?}
Input: a painting, a caption and its language. Output: which of the eight
emotions the caption's author chose. Every system is run twice, once on the
caption alone and once on caption and painting, and both runs are scored. The
difference between the two runs, per language, measures what the image
contributes beyond the text.

\paragraph{\Ttwo{}: how does reception change between languages?}
Input: a painting, the share of a \emph{source} language and a \emph{target}
language. Output: the target's share. On every evaluation painting, the
languages are split at random into \emph{revealed} languages, used only as
sources, and \emph{hidden} languages, used only as targets. No target share
appears anywhere in the input. A system may use all of a painting's revealed
shares, the painting itself, or neither. Training covers all ordered language
pairs. Only the paintings are new at evaluation time.

\paragraph{\Tthree{}: can the image alone tell languages apart?}
Input: a painting and a language. Output: that language's share. With no
caption and no other language, this is the most direct form of the question
whether visual cues mean the same thing across cultures.

\paragraph{Keeping the tasks independent.}
The inputs of one task can reveal another task's answers: \Tone{} captions
carry the labels behind \Ttwo{}'s hidden shares, and \Ttwo{}'s revealed shares
are \Tthree{} targets. An evaluation with hidden annotations should therefore
use disjoint paintings for \Tone{} and \Ttwo{}, and \Tthree{} predictions
should be made without the other tasks' inputs.

\section{Evaluation}
\label{sec:evaluation}

\subsection{Scoring five-annotator labels}
\label{sec:scoring}

\paragraph{\Tone{}.} Macro-F1 over the eight emotions per language, averaged
across languages, so that rare emotions and small languages count equally.

\paragraph{\Ttwo{}: log loss.} For a target share from $n$ annotators, $k$ of
them positive, and a prediction $q \in [0.01, 0.99]$, the loss is
$-\bigl(k \log_2 q + (n-k)\log_2(1-q)\bigr)/n$ bits per annotator, averaged
per (source, target) pair, then per target, then across targets. Log loss is a
proper scoring rule \cite{gneiting2007strictly}: in expectation over the
annotators' sampling, it is minimised by predicting the language's true rate.
Two common alternatives are not. Jensen--Shannon divergence against the
observed share \cite{lin1991divergence} is not a proper scoring rule: with five
annotators and a true rate of 0.9, the prediction that minimises its expected
value is 0.94 (0.83 for a true rate of 0.8), so it rewards overconfidence. It is
also dominated by noise. If every source and target pair on the development set
had the same true rate, five-annotator sampling alone would give the
``copy the source'' prediction an expected divergence of 0.068, two thirds of
the 0.103 it actually scores. These expectations are computed exactly, by
summing over all binomial outcomes. The correlation
between predicted and observed \emph{shifts} (target minus source) is worse: the
two shifts share the source term, so random predictions reach a Pearson
correlation of 0.51 on the development set.

\paragraph{\Tthree{}: within-painting contrast.} The question in \Tthree{} is
whether a system knows which languages respond more positively to a given
painting, not whether it knows that the painting is cheerful. The contrast
metric is the Pearson correlation between predicted and observed shares across
a painting's languages, averaged over paintings with at least three
languages. A painting's overall positivity cancels out, and predicting the same
value for every language scores zero. Log loss is reported alongside it, to
show whether the predictions are plausible proportions.

\paragraph{Noise limits.} Even a system that knew every true rate could not
reach zero loss or perfect contrast. We estimate how close it could get by
placing a beta posterior on each pair's true rate: a per-language beta prior
fitted on the training shares, updated with the pair's own counts. We then
simulate five-annotator samples from these posteriors. On the development set,
the \Ttwo{} log-loss floor is 0.666 bits (95\% interval 0.635--0.696) and the
\Tthree{} contrast ceiling is 0.73 (0.69--0.77). For \Tone{}, two annotators of
the same painting and language choose the same emotion 33.5\% of the time,
against 18.1\% expected by chance. This is a reminder that the label is
personal and the caption carries most of it. These limits are model-based, and
a different prior moves them somewhat.

\subsection{Minimum sizes}
\label{sec:minimums}

A language with a handful of evaluation items can swing a macro-average. A language
counts towards the \Tone{} average only with at least 50 evaluation captions. A
\Ttwo{} target counts only with at least five source languages on at least
three evaluation paintings. Smaller languages are scored and reported separately.
Every development language meets both minimums. \Tthree{} log loss is averaged
over languages with at least 20 evaluation pairs (17 of 22 on the development
set), while contrast uses every language of a painting.

\subsection{Does a system use the image?}
\label{sec:decoys}

In the \Tone{} evaluation file, each real instance has a \emph{decoy}: the
same caption with the painting of another evaluation instance. Rows are
shuffled and their identifiers carry no information, so the two cannot be
told apart, and decoys are excluded from all scores.

\paragraph{Image check.} Take the pairs in which the multimodal run labels
exactly one of the real row and its decoy correctly. If the system ignores the
image, it is equally likely to be right on either, however much randomness it
adds, because the two rows differ only in the image. If it uses the image, it
is right more often on the real row. A one-sided McNemar test
\cite{mcnemar1947note} on these pairs decides. A run passes at $p < 0.05$.

\paragraph{Text check.} Since a real row and its decoy differ only in the image,
a text-only run must label them identically. The share of pairs on which it
does is its \emph{text consistency}, and runs below 0.99 are flagged.

\paragraph{Validation.} We test the check on the development set
(\cref{tab:power}), starting from a frozen mE5 + CLIP classifier
(\cref{sec:baselines}). \emph{Size:} removing the image term gives a run that
ignores the image. Adding independent random label noise to it, at rates from
5\% to 40\%, gives runs that ignore the image but are not deterministic. Over
1,000 such runs per rate, the check passes 4.4--5.8\% of them, as it should at
a 5\% level, while the naive rule ``macro-F1 higher on real rows than on
decoys'' passes about half. \emph{Power:} scaling the image term by
$\lambda \in [0, 1]$ gives runs that use the image to a known degree. We score
each on 1,000 resampled evaluation sets of 5,854 pairs (resampled by
painting; fewer than the 8,057 development pairs, so power is if anything
understated). The check detects use of the image well before it
produces a measurable gain. At $\lambda = 0.05$ the image changes 1.3\% of
predictions and adds 0.002 macro-F1, far inside the gain's bootstrap interval,
yet the check passes 47\% of the time. From $\lambda = 0.3$, where it changes
8\% of predictions, it passes at least 94\% of the time.

\begin{table}[t]
\centering
\small
\begin{tabular}{@{}rrrr@{}}
\toprule
$\lambda$ & \textbf{Changed} & \textbf{Gain} & \textbf{Pass rate} \\
\midrule
0 & 0.0\% & 0.000 & 0.00 \\
0.02 & 0.5\% & +0.001 & 0.22 \\
0.05 & 1.3\% & +0.002 & 0.47 \\
0.1 & 2.6\% & +0.005 & 0.78 \\
0.2 & 5.1\% & +0.006 & 0.74 \\
0.3 & 7.8\% & +0.013 & 0.96 \\
0.5 & 12.8\% & +0.018 & 0.94 \\
1 & 23.9\% & +0.029 & 1.00 \\
\midrule
\multicolumn{3}{@{}l}{Image ignored, random label noise} & 0.04--0.06 \\
\multicolumn{3}{@{}l}{\quad naive rule (F1 real $>$ F1 decoy)} & 0.50--0.51 \\
\bottomrule
\end{tabular}
\caption{Size and power of the image check. A frozen mE5 + CLIP classifier
with its image term scaled by $\lambda$: share of predictions the image
changes, macro-F1 gain over $\lambda=0$ on the development set, and pass rate
over 1,000 resamples of 5,854 pairs. Bottom: pass rates of runs that ignore the
image, over 1,000 runs per noise rate (5--40\%). The gain is over the same
model with its image term removed, not over the separately trained text-only
model of \cref{tab:emotion}.}
\label{tab:power}
\end{table}

\section{Baselines}
\label{sec:baselines}

All systems are trained on the training split and scored on the development
split with the benchmark's scorers.

\paragraph{\Tone{}.} \emph{Majority class} per language.
\emph{TF-IDF}: a linear SVM on character 2--4-grams of the caption,
with CLIP image features \cite{pmlr-v139-radford21a} added for the
multimodal run. \emph{Frozen encoders}: logistic regression on LaBSE
\cite{feng-etal-2022-language} or multilingual-E5 \cite{wang2024multilingual}
sentence embeddings and the language, with CLIP or SigLIP
\cite{zhai2023sigmoid} image features added for the multimodal run.
\emph{Fine-tuned}: XLM-R \cite{conneau-etal-2020-unsupervised} for text, ViT
\cite{dosovitskiy2021vit} for images, and their concatenation, all fine-tuned.
Multilingual SigLIP \cite{zhai2023sigmoid} with both towers
fine-tuned.\footnote{\texttt{google/siglip-base-patch16-256-multilingual}}
\emph{Zero-shot}: Qwen2.5-VL-7B \cite{bai2025qwen25vl}, Gemma~3 12B
\cite{gemma2025gemma3} and Aya Vision 8B \cite{dash2025ayavision}, given the caption alone or the caption and painting,
and the text-only Aya Expanse 8B \cite{dang2024aya}. They answer a multiple-choice question, and we read the
probabilities of the eight option letters, averaged over two option orders to
reduce position bias \cite{zheng2024large}.

\paragraph{\Ttwo{}.} \emph{Predict 0.5}. \emph{Copy the source}, which assumes
no difference between languages. \emph{Target prior}: the target language's
positive share pooled over training paintings. \emph{Blend}:
$w\,s + (1-w)\,\pi_t$ of the source share $s$ and the target prior $\pi_t$.
\emph{Pair calibration}: a logistic map from source to target share for each
language pair. \emph{Multi-source}: logistic regression on all revealed shares
of the painting with target-specific weights, trained on random
revealed/hidden splits of the training paintings, optionally with CLIP image
features. \emph{Persona}: one of the three vision-language models, shown the painting and asked
which emotion a typical speaker of the target language would feel, with the
positive probability mass as the prediction. We use it raw and as two features
added to multi-source: the logit of the persona's positive mass for the target
language minus that for ``a typical person'', and the latter.

\paragraph{\Tthree{}.} \emph{Predict 0.5} and the \emph{language prior}.
\emph{Image features}: logistic regression on frozen CLIP, SigLIP or DINOv2
\cite{oquab2024dinov2} features and the language, with image weights either
shared across languages or specific to each language. \emph{Metadata}: the
same model on WikiArt style and genre instead of pixels.
\emph{Nearest paintings}: each language's mean share over the 25 most similar
training paintings (CLIP), shrunk towards its prior. \emph{Persona} as in
\Ttwo{}: raw, and as the same two features added to the language prior.

\begin{table}[t]
\centering
\small
\setlength{\tabcolsep}{4pt}
\resizebox{\columnwidth}{!}{%
\begin{tabular}{@{}lccll@{}}
\toprule
\textbf{\Tone{}} (macro-F1) & \textbf{Text} & \textbf{MM} & $\Delta$ {\scriptsize [95\% CI]} & \textbf{Img.\ $p$} \\
\midrule
Majority class & 0.068 & -- & -- & -- \\
TF-IDF (+ CLIP) & 0.531 & 0.529 & $-$0.002 {\scriptsize [$-$.012, +.009]} & $<10^{-6}$ \\
LaBSE + CLIP & 0.398 & 0.403 & +0.004 {\scriptsize [$-$.009, +.015]} & $<10^{-6}$ \\
LaBSE + SigLIP & 0.398 & 0.406 & +0.008 {\scriptsize [$-$.006, +.021]} & $<10^{-6}$ \\
mE5 + CLIP & 0.372 & 0.397 & \textbf{+0.024} {\scriptsize [+.013, +.035]} & $<10^{-6}$ \\
mE5 + SigLIP & 0.372 & 0.389 & \textbf{+0.017} {\scriptsize [+.004, +.028]} & $<10^{-6}$ \\
XLM-R + ViT, fine-tuned & 0.549 & 0.535 & \textbf{$-$0.014} {\scriptsize [$-$.028, $-$.001]} & 0.0009 \\
mSigLIP, fine-tuned & 0.492 & 0.503 & +0.011 {\scriptsize [$-$.002, +.020]} & 0.0001 \\
Qwen2.5-VL-7B, zero-shot & 0.255 & 0.304 & \textbf{+0.049} {\scriptsize [+.028, +.065]} & $<10^{-6}$ \\
Gemma 3 12B, zero-shot & 0.377 & 0.398 & \textbf{+0.021} {\scriptsize [+.008, +.032]} & $<10^{-6}$ \\
Aya Vision 8B, zero-shot & 0.251 & 0.269 & \textbf{+0.018} {\scriptsize [+.005, +.030]} & $<10^{-6}$ \\
Aya Expanse 8B, zero-shot & 0.238 & -- & -- & -- \\
\bottomrule
\end{tabular}}
\caption{\Tone{} on the development set: text-only and multimodal (MM) runs,
the gain from the image ($\Delta$, with a paired bootstrap interval over
paintings; bold where it excludes zero) and the image check's McNemar $p$
(pass at $p<0.05$). Image-only ViT: 0.163.}
\label{tab:emotion}
\end{table}

\begin{table}[t]
\centering
\small
\begin{tabular}{@{}lc@{}}
\toprule
\textbf{\Ttwo{}} & \textbf{Log loss} $\downarrow$ \\
\midrule
Predict 0.5 & 1.000 \\
Copy the source & 1.053 \\
Target prior & 0.881 \\
Blend & 0.795 \\
Pair calibration & 0.790 \\
Multi-source & 0.730 \\
Multi-source + CLIP & \textbf{0.715} \\
Persona, Qwen2.5-VL & 1.248 \\
Persona, Gemma 3 & 1.553 \\
Persona, Aya Vision & 1.478 \\
Multi-source + CLIP + persona & 0.715--0.717 \\
\midrule
Noise floor & 0.666 \\
\bottomrule
\end{tabular}
\caption{\Ttwo{} on the development set (21 target languages). Bootstrap
95\% intervals over paintings: blend 0.728--0.857, multi-source + CLIP
0.633--0.780; paired differences in \cref{sec:analysis}.}
\label{tab:shift}
\end{table}

\begin{table}[t]
\centering
\small
\begin{tabular}{@{}lcc@{}}
\toprule
\textbf{\Tthree{}} & \textbf{Contrast} $\uparrow$ & \textbf{Log loss} $\downarrow$ \\
\midrule
Predict 0.5 & 0.000 & 1.000 \\
Language prior & 0.364 & 0.868 \\
\multicolumn{3}{@{}l}{\emph{Shared image weights}} \\
\quad CLIP & 0.370 & 0.767 \\
\quad SigLIP & 0.370 & 0.775 \\
\quad DINOv2 & 0.370 & 0.807 \\
\multicolumn{3}{@{}l}{\emph{Language-specific image weights}} \\
\quad CLIP & \textbf{0.449} & \textbf{0.750} \\
\quad SigLIP & \textbf{0.449} & 0.757 \\
\quad DINOv2 & 0.432 & 0.788 \\
Style + genre only & 0.426 & 0.833 \\
Nearest paintings (CLIP) & 0.393 & 0.793 \\
\multicolumn{3}{@{}l}{\emph{Persona (Qwen2.5-VL / Gemma 3 / Aya Vision)}} \\
\quad by language & .048/.016/.019 & 1.23/1.53/1.50 \\
\quad no language & 0/0/0 & 1.30/1.70/1.70 \\
\quad prior + persona & .381/.371/.362 & .784/.804/.822 \\
\midrule
Noise ceiling & 0.73 & -- \\
\bottomrule
\end{tabular}
\caption{\Tthree{} on the development set (82 paintings; log loss over the
17 languages with at least 20 pairs).
Bootstrap 95\% intervals over paintings: language-specific CLIP
0.384--0.509, language prior 0.300--0.424; paired differences in
\cref{sec:analysis}.}
\label{tab:look}
\end{table}

\section{Results and Analysis}
\label{sec:analysis}

The development set has 86 paintings, so single-system intervals are wide
(\cref{tab:shift,tab:look}). Comparisons below therefore use a paired
bootstrap \cite{efron1994introduction}: 5,000 resamples of the development
paintings, each scored with the full aggregation of the official metric, and
the same resamples for both systems. We report the difference with its 95\%
interval.

\paragraph{Using the image is not the same as gaining from it.}
Every multimodal baseline passes the image check, so all of them condition on
the painting. Only the weakest text encoder gains from it reliably: adding
image features to mE5 raises macro-F1 by +0.024 [+0.013, +0.035] with CLIP and
+0.017 [+0.004, +0.028] with SigLIP. For LaBSE the gains (+0.004, +0.008) and
for TF-IDF ($-$0.002) are within noise, and the mE5 gain exceeds the LaBSE gain
by +0.020 [+0.009, +0.033]. Fine-tuned, XLM-R is the strongest text model
(0.549), and concatenating image features lowers its score by $-$0.014
[$-$0.028, $-$0.001]. Fine-tuning both
towers of multilingual SigLIP gives a small gain that is not reliable (+0.011
[$-$0.002, +0.020]). The image carries real but small information about the
caption's emotion, and a better text model already captures most of it.

\paragraph{Do vision-language models look?}
Yes, and they gain the most from it. Shown the painting as well as the
caption, Qwen2.5-VL improves by +0.049 [+0.028, +0.065], Gemma~3 by +0.021
[+0.008, +0.032] and Aya Vision by +0.018 [+0.005, +0.030], and all three
pass the image check ($p<10^{-6}$). The gain depends on seeing the right
painting: on decoy rows, Qwen2.5-VL falls to 0.252, its caption-only level,
while Gemma~3 (0.361) and Aya Vision (0.235) fall below their caption-only
scores (0.377 and 0.251), so a mismatched painting misleads them. This fits the pattern above: the
image helps most where the text model is weakest. Zero-shot, all four models
are far below the TF-IDF classifier (0.238--0.398 vs.\ 0.531). Even fine-tuned
multilingual SigLIP (0.492) does not reach it. Character n-grams learned from
the training captions remain the strongest cheap baseline.

\paragraph{Other languages predict a target better than its own prior.}
In \Ttwo{}, copying a single source is no better than predicting 0.5
(+0.053 bits [$-$0.070, +0.170]), because a unanimous source becomes an
overconfident prediction. The target's own prior is better than both
($-$0.119 [$-$0.173, $-$0.063] against 0.5), and blending it with the source
improves on it further ($-$0.086 [$-$0.133, $-$0.048]). Calibrating each
language pair separately adds nothing measurable ($-$0.006 [$-$0.019, +0.004]).
What helps is using all revealed languages of the painting: multi-source
improves on the blend by $-$0.066 [$-$0.089, $-$0.046]. The painting's image
adds a small further gain ($-$0.015 [$-$0.033, $-$0.002]), bringing the score
within 0.05 bits of the noise floor. Much of what makes a painting positive for one language
is shared with others, and the remainder is small relative to sampling noise.

\paragraph{Related languages diverge less, but not always.}
To ask which languages differ, we estimate for each pair of languages the
squared difference of their true rates over all training and development paintings both
annotated (210 pairs of 21 languages, median 376 paintings). We remove the
binomial noise with the unbiased correction
$\widehat{(p_a-p_b)^2} - \hat v_a - \hat v_b$, $\hat v = \hat p(1-\hat p)/(n-1)$.
Noise is 59\% of the raw squared difference. Of the remaining divergence, 69\%
is painting-specific, i.e.\ not explained by one language being more positive
overall, which is the part \Tthree{}'s contrast metric scores. We correlate
it with URIEL distances \cite{littell-etal-2017-uriel}, as cosine distances
between lang2vec vectors\footnote{Emakhuwa is absent from URIEL; we use
Makhuwa-Meetto (\texttt{mgh}).}, using Mantel permutation tests over languages
(10,000 permutations) because pairs share languages. Painting-specific
divergence rises with genetic distance (Spearman $\rho = 0.24$, $p = 0.001$),
and this holds with any single language left out ($p \le 0.03$). No other
distance survives a Bonferroni correction over our 18 tests: geographic
distance and being in the same region show no association. The genetic effect
comes mostly from Niger-Congo languages, which agree closely with each other.
Indonesian and Malay, nearly mutually intelligible, diverge more than the
average unrelated pair (0.048 vs.\ 0.027). Kyrgyz is the most divergent
language, appearing in all eight most divergent pairs. Since each language's
annotators are a single recruited group, such outliers may reflect the group
as much as the culture.

\paragraph{Shared image features know the painting, not the culture.}
In \Tthree{}, image features with weights shared across languages improve
log loss over the language prior ($-$0.101 bits [$-$0.157, $-$0.043] with CLIP)
but not contrast: the difference is +0.006 [$-$0.004, +0.016] with CLIP, and
the same with SigLIP and DINOv2. They learn how positive a painting is for
everyone. Language-specific weights raise contrast by +0.078
[+0.036, +0.121] over shared ones with CLIP, +0.079 with SigLIP and +0.062 with
DINOv2, all with intervals above zero, so some visual properties are read
differently by different languages. The three encoders are indistinguishable
from each other. Style and genre alone, without pixels, also beat the prior
(+0.062 [+0.002, +0.120]), and the language-specific CLIP model is not
reliably better than them (+0.022 [$-$0.024, +0.068]). This suggests that much of the cross-language contrast
concerns kinds of painting (e.g.\ religious scenes, abstraction) rather than
individual images.

\paragraph{Persona prompting.}
Can a vision-language model, told to answer as ``a typical Hausa speaker'',
reproduce how languages differ? Not as a predictor on its own. In \Tthree{},
the persona predictions reach a contrast of 0.048 (Qwen2.5-VL), 0.016
(Gemma~3) and 0.019 (Aya Vision), against 0.364 for the language prior, and
their log loss (1.23--1.53 bits) is worse than predicting 0.5
(\cref{tab:look}). The models are nearly certain (the positive mass is below
0.05 or above 0.95 for 58\%, 77\% and 79\% of painting--language pairs), and
their answers vary across a painting's languages far less than across
paintings (standard deviation 0.02 vs.\ 0.25 for Qwen2.5-VL, 0.07 vs.\ 0.39
for Gemma~3, 0.03 vs.\ 0.22 for Aya Vision).
As features, they help log loss: adding the persona to the language prior
improves it by $-$0.084 bits [$-$0.134, $-$0.037] with Qwen2.5-VL. That gain
comes from the persona-free answer, i.e.\ from how positive the painting looks,
which shared CLIP features already capture ($-$0.101). The language-specific
part, which alone can rank languages within a painting, raises contrast by
+0.017 [$-$0.002, +0.035] with Qwen2.5-VL, +0.006 [$-$0.001, +0.014] with
Gemma~3 and $-$0.002 [$-$0.028, +0.023] with Aya Vision. For none of the
models do any of the three ways we tried of adding it (one shared weight, one
weight per language, or the difference from the persona-free answer) give a
gain whose interval excludes zero, and all stay well below language-specific
CLIP features ($-$0.067 [$-$0.112, $-$0.023] for the best). In \Ttwo{}, the
raw persona is worse than predicting 0.5 (1.25--1.55 bits), and the persona
features leave multi-source unchanged ($-$0.005 [$-$0.012, +0.002] at best,
and nothing once CLIP features are present). What the models say about a
language's speakers is mostly a guess about the painting.

\section{Conclusion}

ArtEmotion-28 holds the painting fixed and varies the viewer's language,
which lets it ask whether a model uses the image and whether it knows how
languages receive it. On both questions the image proves easy to condition on
and hard to gain from. Every multimodal baseline passes the image check, but the
painting improves emotion classification only for weak text models, and
zero-shot vision-language models, which gain the most, remain well below a
character n-gram classifier. Across languages, most of what makes a painting
positive is shared: other languages' responses bring predictions close to the
noise floor, and image features with shared weights learn how positive a
painting is for everyone rather than for whom. Language-specific weights do
separate languages, largely through the kind of painting, while asking a model
to answer as a speaker of a language does not. We release the splits, scorers,
image check and baselines at
\url{https://github.com/artemotion-28/artemotion-28/tree/main/benchmark} so that future systems can be compared on what they
gain from the image, not only on their scores.

\section*{Limitations}

The paintings are mostly European works from WikiArt, so the benchmark
measures how speakers of different languages receive European art, not art
from their own traditions. Language stands in for culture, although the
speakers of one language do not share one culture, and each language's
annotators are one recruited group, not a sample of its speakers. Most targets in \Ttwo{} and \Tthree{} come
from five annotators. Our metrics and noise limits account for this, but
small differences between systems remain hard to resolve, and the development
set (86 paintings) is small. In \Tone{} the label is chosen by the caption's
author, which gives text an inherent advantage. The decoy check detects
whether the image is used, not whether it is used well.

\section*{Ethics Statement}

The images are third-party artworks from WikiArt and are distributed for
research only, without relicensing. The annotations are released under CC
BY~4.0 with annotator identifiers removed. The annotations were collected by
\citet{mohamed-etal-2024-culture}, who describe annotator recruitment and
compensation. Zero-shot experiments used open-weight models run
locally. A benchmark
of cultural differences risks being read as a set of fixed cultural traits:
the differences we report are tendencies of particular annotator groups
responding to particular paintings.

\bibliography{custom,dataset}

\end{document}